\documentclass[letterpaper]{article} % DO NOT CHANGE THIS
\usepackage[preprint]{aaai2027}
\usepackage[hyphens]{url}
\usepackage{graphicx}
\usepackage{natbib}
\usepackage{caption}
\usepackage{algorithm}
\usepackage{algorithmic}
\usepackage{booktabs}
\usepackage{amsmath,amssymb,amsfonts}
\usepackage{tikz}
\newcommand{\xmark}{\textbf{\textsf{X}}}
\usetikzlibrary{arrows.meta,positioning,fit,backgrounds,calc}

\title{ConServe: Decoupled Prefill-Decode Power Management\\
as Load-Adaptive Orchestrator for High Throughput LLM Serving}

\author{%
    Zhuopeng Wang\equalcontrib,
    Minxian Xu\equalcontrib,
    Yan Wang\corresponding,
    Zhengkun Liu
}

\affiliations{%
    Correspondence to Yan Wang (\texttt{cswy@imu.edu.cn})
}

\begin{document}
\maketitle

\begin{abstract}
Prefill--decode (PD) disaggregation has emerged as the dominant architecture for
large language model (LLM) serving, separating the compute-bound prefill and memory-bound decode phases
onto dedicated GPU instances. However, our profiling reveals an overlooked inefficiency:
the decode instance remains stalled on memory bandwidth for most of its execution yet
continues to draw near-peak power. Because decode is memory-bound, raising power or
frequency yields negligible latency improvement. We present ConServe, a cross-instance
power orchestration framework that reclaims this wasted energy while preserving
service-level objectives (SLOs) under high load. ConServe keeps the prefill instance
at peak power for low time-to-first-token, while dynamically adjusting the decode
instance's power based on the composition of in-flight requests. It employs conformal
prediction to produce distribution-free decode-length intervals that provably bound
SLO-violation rates, uses model-predictive control to set power limits when in-flight
batches consist primarily of long requests, and applies laxity-aware scheduling to
shield tight-deadline requests from queueing delays. Experiments on heterogeneous
testbeds serving Llama-3-8B demonstrate 22\% system energy reduction and 27\% SLO improvement
over state-of-the-art baselines.
\end{abstract}

% =====================================================================
\section{Introduction}
LLM serving has entered a high-throughput regime where
production systems sustain GPU utilization near saturation. Under such loads,
two challenges emerge. First, service-level objectives (SLOs) become difficult
to satisfy: unpredictable output lengths~\citep{lmsys} drive violation rates
into double digits~\citep{brownoutserve}. Second, energy costs mount as GPUs
remain at peak power throughout operation~\citep{niu2026tokenpowerbench,niu2025energy},
compounding across billions of requests and imposing substantial environmental
and operational burdens~\citep{fu2026co2,krupp2026promoting}. Current systems
thus face a tension between latency targets and energy efficiency.

Prefill--decode (PD) disaggregation~\citep{distserve,splitwise} has become the
standard architecture for high-throughput serving. It assigns the compute-bound
prefill phase and the memory-bound decode phase to separate GPU instances,
eliminating interference~\citep{vllm,sarathi} and enabling independent scaling.
While disaggregation was designed to improve throughput, its energy profile
remains largely unexplored.

\begin{figure}[t]
\centering
\includegraphics[width=\columnwidth]{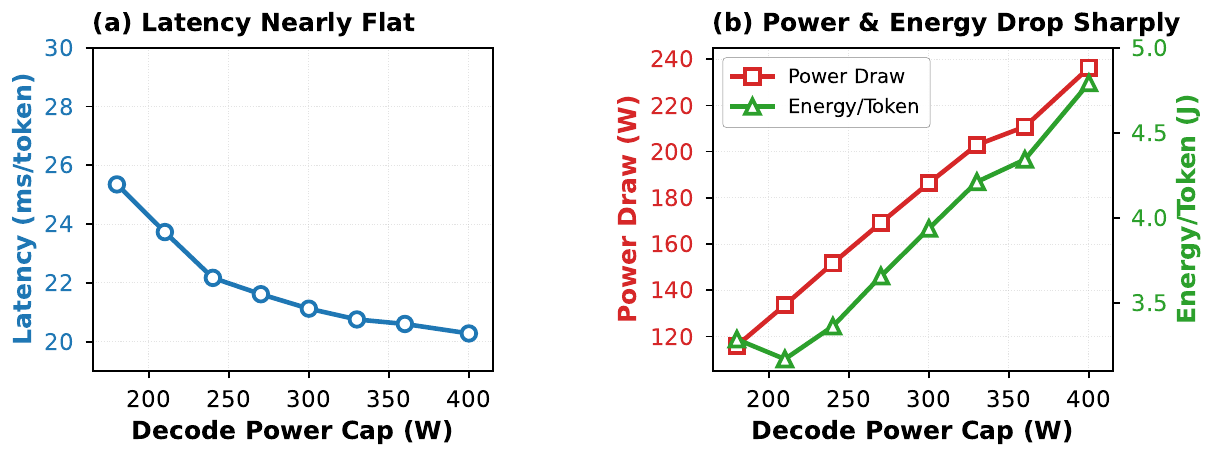}
\caption{\textbf{Power-performance asymmetry in memory-bound decode.}
Decreasing decode instance power from 400W to 180W can lead to: (a) per-token latency increases
by only 25\%, while (b) energy consumption drops by 40\%. This gap reveals that
the decode instance cannot convert power into speed due to memory bandwidth saturation.}
\label{fig:motivation}
\end{figure}

To understand the energy characteristics under sustained high load, we profile both
instances during serving. Figure~\ref{fig:motivation} shows that sweeping the decode
instance's power cap from 400W to 180W increases per-token latency by only 25\% while
reducing energy consumption by 40\%. Because the decode instance is memory-bound. Its
compute units remain stalled on DRAM bandwidth for over 80\% of execution. Lowering GPU
frequency has minimal impact on throughput. ConServe exploits this power-performance gap.

\paragraph{Core insight.}
Figure~\ref{fig:motivation} reveals a fundamental inefficiency in disaggregated serving:
the decode instance draws near-peak power throughout execution yet delivers minimal
performance gains because memory bandwidth, not compute, limits throughput. Halving the
decode power cap slows per-token generation by only 25\% while eliminating 40\% of
energy cost, which leaves room for balancing performance.

Disaggregation physically separates the two phases, but existing systems leave both
instances at peak power. This is correct for prefill: it is compute-bound and benefits
from high frequency, but wasteful for decode. Lowering decode frequency reclaims energy
at modest latency cost, while intelligent scheduling protects SLOs by reordering queues
to prioritize urgent requests. These two mechanisms address orthogonal objectives and
must be co-designed.

The challenge lies in deciding when to lower decode power without
violating SLOs, which requires knowing each request's decode length before
generation begins. Existing systems either fix power at peak (wasting energy)
or apply hand-tuned thresholds (risking SLO violations). We instead predict
decode length as a conformal prediction interval~\citep{conformal} with
distribution-free coverage guarantees. The decode instance uses the interval's
lower bound to throttle safely, while the scheduler uses the upper bound to
prioritize urgent requests.

We present \textbf{ConServe}, a cross-instance power orchestrator for
high-throughput LLM serving. ConServe employs a lightweight predictor to
generate decode-length distributions, applies split-conformal calibration to
produce coverage-guaranteed intervals, uses chance-constrained model-predictive
control to select the lowest safe power level, and deploys CLASP (a conformal
laxity-aware scheduler) to reorder both queues by deadline urgency. The system
operates as a control layer atop an unmodified disaggregated engine.

Experiments on A100, A800, and V100 testbeds running Llama-3-8B under sustained
high load show that ConServe achieves 15--24\% energy reduction and 11--27\% SLO improvement over state-of-the-art baselines.

Our major contributions are:
\begin{itemize}
\item \textbf{Cross-instance power orchestration:} Disaggregated serving enables
asymmetric power control. The decode instance wastes energy at near-peak power while
stalled on memory, while prefill benefits from peak power.

\item \textbf{Conformal prediction for SLO guarantees:} Split-conformal prediction
generates decode-length intervals with distribution-free coverage, establishing a
formal connection between predictor coverage and SLO-violation rate.

\item \textbf{Laxity-aware scheduling:} CLASP reorders both prefill and decode queues
by deadline urgency, protecting tight-deadline requests while enabling aggressive
power reduction.
\end{itemize}

% =====================================================================
\section{Related Work}
\paragraph{Disaggregated LLM serving.} DistServe~\citep{distserve},
Splitwise~\citep{splitwise}, and DOPD~\citep{dopd} separate prefill and decode
onto dedicated GPU instances to eliminate phase interference. Recent work~\citep{mooncake,podattention,adrenaline} further optimizes
transfer efficiency and resource allocation. These systems focus on throughput and treat per-instance power as fixed, leaving both
at peak. ConServe exploits the distinct power-performance characteristics of each
instance, keeping prefill at peak while throttling the memory-bound decode instance.

\paragraph{Energy management for LLM inference.} GPU dynamic voltage and frequency scaling (DVFS) has been applied to
DNN training~\citep{zeus,perseus} and carbon-aware inference~\citep{clover,ecoserve}.
Recent work characterizes energy consumption in LLM serving~\citep{niu2026tokenpowerbench,
niu2025energy,fu2026co2,krupp2026promoting} and proposes power capping~\citep{power_capping,
knowyourenemy}. DynamoLLM~\citep{dynamollm}, ThrottLL'eM~\citep{throttllem}, and
SLO-aware DVFS~\citep{kakolyris2024slo} adjust GPU frequency to reduce energy under
latency constraints. Recent systems~\citep{tapas,festina,enpu} explore thermal-aware
and fine-grained power control. These approaches target single-instance serving where
prefill and decode share one power state, relying on hand-tuned thresholds that lack
formal SLO guarantees. ConServe instead leverages disaggregation to control each
instance independently and replaces heuristic thresholds with chance-constrained
control whose risk is certified through conformal prediction~\citep{conformal},
providing distribution-free coverage guarantees that translate directly into
system-level SLO-violation bounds.

\paragraph{Length prediction and scheduling.} Clockwork~\citep{shepherd} and
FastServe~\citep{fastserve} exploit predictable execution times for improved scheduling.
DistServe~\citep{distserve} and Sarathi~\citep{sarathi} enhance batching through
chunked prefill. Speculative decoding~\citep{specinfer,magicdec} accelerates generation.
Recent work~\citep{learningtorank,onlinescheduling_llm,robust_kvcache} addresses
scheduling under output-length uncertainty. Existing schedulers typically use point
estimates with separately tuned aging mechanisms to prevent starvation. ConServe employs
conformal length intervals to compute deadline-aware laxity, unifying short-job
prioritization and starvation avoidance into a single urgency metric. Operating at
both pipeline stages, ConServe protects tight-deadline requests while shaping decode
batches to enable aggressive power reduction.

% =====================================================================
\section{Background and Problem Formulation}

\subsection{Prefill-Decode Disaggregation}
Disaggregated LLM serving~\citep{distserve,splitwise} partitions inference into two
phases executed on separate GPU instances. The prefill instance $G_p$ processes input
prompts and generates key-value (KV) caches, which are transferred over a fast
interconnect to the decode instance $G_d$. The decode instance then performs
autoregressive token generation. Each request $r_i$ flows through three stages:
prefill on $G_p$ (compute-bound), KV transfer with cost $C_{\mathrm{kv}}(r_i)$,
and decode on $G_d$ (memory-bound) producing $L_i$ output tokens. This separation
eliminates phase interference~\citep{orca} and enables independent scaling.

\subsection{Motivation: Where Does Power Go Under High Load?}
To understand energy behavior under high load, we profile both instances during
serving (Figure~\ref{fig:motivation}). The prefill instance operates at high compute
utilization and benefits from peak power. The decode instance, however, exhibits a
critical inefficiency: despite spending over 80\% of execution stalled on memory
bandwidth, it continues to draw near-peak power. Sweeping decode power from 400W
to 180W reduces energy by 40\% while increasing per-token latency by only 25\%.

This asymmetry reveals a fundamental mismatch between hardware provisioning and
workload characteristics. GPUs are designed for compute-intensive workloads where
power translates directly to throughput. Decode, however, is limited by off-chip
memory bandwidth, a resource unaffected by frequency scaling. Disaggregation physically
separates the two phases, yet conventional systems apply uniform power policies,
leaving the memory-bound decode instance drawing compute-level power for memory-level
work. The result is energy spent without performance returned.

More subtly, disaggregation creates a control opportunity unavailable in single-instance
serving: the two instances can now operate at different power states simultaneously.
The prefill instance remains at peak to preserve prompt processing throughput, while
the decode instance scales down when batch composition permits. Exploiting this
requires solving two coupled challenges. First, when is it safe to lower decode power
without violating SLOs? This depends on predicting request lengths before generation
completes, a fundamentally uncertain task. Second, even with perfect power control,
queueing delays under high load can cause SLO violations that no amount of added
power can rescue. Energy reclamation and SLO protection are orthogonal objectives:
one requires opportunistic decode throttling, the other requires intelligent queue
reordering. ConServe addresses both through conformal prediction-driven control and
laxity-aware scheduling.

\subsection{Problem: Energy-SLO Co-Optimization Under Uncertainty}
\paragraph{System model.} Each instance's power $P_p(t)$ and $P_d(t)$ can be adjusted
within $[\underline{P},\overline{P}]$ via GPU DVFS. Under high load, requests arrive
with latency $\ell_i$ and SLO deadline $D_i = d_0 + \beta L_i$, where $d_0$ is the
fixed latency budget and $\beta$ is the per-token allowance. Total energy consumption
is $E = \int (P_p(t)+P_d(t))\,dt$. We optimize the energy-delay product (EDP)
$\mathrm{EDP}=E\cdot\bar{\ell}$ as our efficiency metric.

\paragraph{Objective.} Let $\pi=(P_p,P_d)$ denote the power-control policy. We seek
\begin{equation}
\min_{\pi}\ \ E(\pi)\cdot\bar{\ell}(\pi)
\quad\text{subject to}\quad
\Pr\!\big[\ell_i > D_i\big] \le \epsilon .
\label{eq:obj}
\end{equation}

\paragraph{Challenge: prediction-dependent control.} The decode length $L_i$ determines
both the power decision and the deadline $D_i$, yet it remains unknown until generation
completes. We must commit to a power level at prefill time based on a prediction.
Let $\hat{P}(L\mid \mathrm{prompt}_i)$ denote the predicted length distribution.
A conformal predictor calibrates this distribution into an interval
$[\underline{L}_i, \overline{L}_i]$ satisfying
\begin{equation}
\Pr[L_i \in [\underline{L}_i, \overline{L}_i]] \ge 1 - \alpha,
\label{eq:conformal-interval}
\end{equation}
where $\alpha$ controls the target miscoverage rate. The controller operates on this
interval rather than the true $L_i$, introducing risk that we bound through conformal
guarantees.

% =====================================================================
\section{Method}

\subsection{Framework Overview}

\begin{figure*}[t]
\centering
\includegraphics[width=\textwidth]{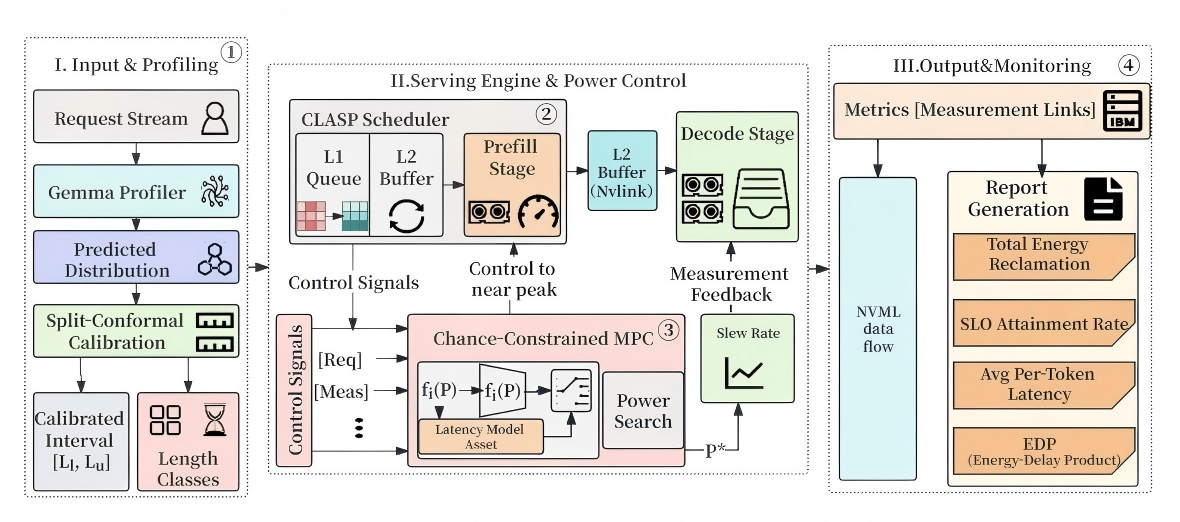}
\caption{\textbf{ConServe architecture.}
(1)Conformal predictor generates length intervals and classes;
(2)CLASP scheduler orders requests through prefill (peak power) and decode stages;
(3)MPC controller optimizes decode power $P^*$ under chance constraints;
(4)Monitoring tracks energy, SLO, latency, and EDP metrics.}
\label{fig:arch}
\end{figure*}

ConServe operates as a closed-loop control layer atop an unmodified disaggregated
serving engine. Figure~\ref{fig:arch} illustrates the architecture and control flow.
The system comprises three components that operate in sequence:

\textbf{(1) Uncertainty-aware length prediction}. When a request arrives, a conformal
predictor generates a calibrated decode-length interval $[\underline{L}_i, \overline{L}_i]$
with guaranteed coverage $1-\alpha$. This interval quantifies prediction uncertainty
and propagates it to downstream decisions.

\textbf{(2) CLASP: laxity-aware scheduling}. The conformal interval guides a two-stage
scheduler that orders both the prefill and decode queues. At the prefill entry (L1),
requests are prioritized by deadline urgency to protect tight-deadline work from
queueing delays. At the decode dispatch (L2), laxity ties are broken by length class
to shape homogeneous batches, enabling aggressive power reduction.

\textbf{(3) Chance-constrained power control}. A model-predictive controller observes
the in-flight decode batch and selects the lowest power level that keeps projected
SLO violations within the conformal budget $\alpha$. The prefill instance remains at
peak power to preserve throughput; the decode instance adjusts dynamically based on
batch composition. The formal connection between conformal coverage and SLO-violation
rate is established through split-conformal calibration.

\subsection{Uncertainty-Aware Length Prediction}
Both the power controller and the scheduler depend on knowing how long a request will
decode before generation begins. We treat this signal not as a point estimate but as
a calibrated interval, ensuring that every downstream decision inherits a formal bound
on its error rate.

\paragraph{Base predictor.} We employ a Gemma-2-2B model~\citep{gemma} with a LoRA
adapter~\citep{lora} to map each input prompt $x_i$ to a categorical distribution
over $K=20$ decode-length classes with 50-token granularity (class 1: [0, 50), class 2:
[50, 100), etc.). Let $\theta_{\text{base}}$ denote the frozen base model parameters
and $\Delta\theta$ the low-rank adaptation matrices. The predictor computes
\begin{equation}
\hat{P}(L \mid x_i; \theta_{\text{base}}, \Delta\theta) = \text{softmax}(W_{\text{out}} h_i + b),
\label{eq:predictor}
\end{equation}
where $h_i = \text{Gemma}(x_i; \theta_{\text{base}}) + \text{LoRA}(x_i; \Delta\theta)$
is the adapted representation. The forward pass requires tens of milliseconds, negligible
compared to the hundreds of tokens generated during 8B decode, and runs asynchronously,
introducing no serving-path overhead.

\paragraph{Conformal calibration.} Point estimates are unsafe for power decisions:
underestimating length can throttle a request into missing its deadline. We calibrate
the predictor using split-conformal prediction~\citep{conformal} to produce an interval
$[\underline{L}_i, \overline{L}_i]$ with guaranteed coverage. Given a calibration set
$\{(x_j, L_j)\}_{j=1}^n$, we compute the nonconformity score for each sample as
\begin{equation}
s_j = 1 - \sum_{k=1}^{c(L_j)} \hat{P}(k \mid x_j),
\label{eq:nonconformity}
\end{equation}
where $c(L_j) = \lceil L_j / 50 \rceil$ maps the true token count to its class index. This
measures how much probability mass the predictor assigns to classes below the true
length. We select the $\lceil(1-\alpha)(n+1)\rceil$-th order statistic $\hat{q}_\alpha$
of these scores. For a new request $i$, the conformal interval is constructed as
\begin{equation}
\begin{aligned}
[\underline{L}_i, \overline{L}_i] = \bigg[&\arg\min_k \sum_{m=1}^k \hat{P}(m \mid x_i) \ge \hat{q}_\alpha, \\
&\arg\min_k \sum_{m=1}^k \hat{P}(m \mid x_i) \ge 1-\hat{q}_\alpha\bigg],
\end{aligned}
\label{eq:conformal-interval-construction}
\end{equation}
guaranteeing $\Pr[L_i \in [\underline{L}_i, \overline{L}_i]] \ge 1-\alpha$ without
distributional assumptions. The controller consumes the coverage-backed lower bound
$\underline{L}_i$ to commit to low power only when a request is confidently long.

\subsection{CLASP: Conformal Laxity-Aware Stage-wise Prioritization}
Under overload, adding power cannot rescue a request already late in the queue, and
a memory-bound decode phase barely accelerates under higher frequency. Meeting deadlines
becomes a queueing problem rather than a power problem. \textbf{CLASP} orders both
queues in the disaggregated pipeline by a single calibrated priority metric, serving
dual purposes: protecting tight-deadline requests and shaping the decode batch into
a form the power controller can exploit.

\paragraph{Priority by conformal laxity.} Rather than ordering by length estimates (which
reduces to shortest-job-first and ignores actual deadline slack). CLASP orders by
\emph{laxity}, the remaining deadline budget minus projected remaining service time:
\begin{equation}
\lambda_i(t) = D_i - (t - a_i) - \hat{s}_i(t),
\label{eq:laxity}
\end{equation}
where $a_i$ is the arrival time, $D_i = d_0 + \beta \overline{L}_i$ is the deadline
computed from the conformal upper bound $\overline{L}_i$, and $\hat{s}_i(t)$ is the
estimated remaining service time. For a request in the prefill queue, $\hat{s}_i(t)$
includes the predicted prefill time plus the full decode time projected from
$\overline{L}_i$. For a request already in decode, $\hat{s}_i(t)$ is the remaining
decode time based on tokens left to generate and the current latency model $\tau(B,P)$.
Requests dispatch least-laxity-first: those with the smallest $\lambda_i(t)$
go first. This offers two properties absent from length-based sorting. First,
short-output requests naturally acquire low laxity due to their smaller deadline
budgets ($\beta \overline{L}_i$ is small) and rise to the front (short-job priority
emerges from urgency rather than being explicitly imposed. Second, anti-starvation
is intrinsic: as a request waits, $(t-a_i)$ grows and its laxity $\lambda_i(t)$ falls
monotonically, guaranteeing that even long requests eventually reach the head before
missing their deadlines. No hand-tuned aging term is required.

\paragraph{Stage-wise co-design.} The disaggregated pipeline provides two ordering
points, and CLASP leverages each for a distinct purpose. (1) At the \textbf{prefill-entry}
stage, requests are ordered by laxity to admit tight-deadline work ahead of slack work.
This is where SLO protection occurs: under overload, the backlog concentrates here, and
ordering only the downstream buffer would leave it untouched. (2) At the
\textbf{decode-dispatch} stage, CLASP breaks laxity ties by conformal length class,
grouping requests of the same class into the dispatch window. This is not a secondary
SLO pass but rather a handoff to the controller: a class-coherent window drives the
batch's long-request fraction $\rho_{\text{long}}$ toward $0$ or $1$ rather than an
ambiguous mixture, enabling the MPC to commit to a single low power level instead of
hedging across a heterogeneous batch. Scheduling thus serves dual functions: protecting
deadlines at entry and shaping the workload consumed by the energy controller
at dispatch. This coupling is only possible once the two phases are physically separated.

\subsection{Cross-Instance Power Control via Chance-Constrained MPC}
The controller exploits the asymmetry between the two instances. The prefill instance
is compute-bound and offers minimal frequency-scaling headroom, so it remains pinned
near peak power $\overline{P}$ to minimize time-to-first-token. The decode instance,
however, is memory-bound: during long generation, compute units stall on HBM traffic,
allowing power reduction to reclaim energy at modest latency cost. Rather than applying
a static per-request mapping from length to power. would collapse into hand-tuned
thresholds. We employ a receding-horizon model-predictive control (MPC) that reasons over
the entire in-flight batch and operates at a certified risk level.

\paragraph{System model.} We profile offline a decode latency model $\tau(B,P)$:
per-token time as a function of in-flight batch size $B$ and decode power cap $P$,
measured empirically on the testbed (higher $B$ and lower $P$ both increase $\tau$).
At each control interval, the controller observes the set of in-flight decode requests
$\mathcal{B}$; for each request $i$, it knows the elapsed decode time, an estimate
of tokens generated so far $g_i$, and the conformal length interval
$[\underline{L}_i,\overline{L}_i]$.

\paragraph{Chance-constrained feasibility.} For a candidate power level $P$, request
$i$ is projected to complete at
\begin{equation}
\hat{f}_i(P) = t_{\text{cur}} + \tau(B, P) \cdot \max(0, L_i^\ast - g_i),
\label{eq:finish-time}
\end{equation}
where $t_{\text{cur}}$ is the current time and $L_i^\ast$ is a binding length
bound from the conformal interval (upper bound $\overline{L}_i$ for conservative
estimates, lower bound $\underline{L}_i$ for aggressive power reduction). We define
the feasibility indicator
\begin{equation}
\mathbb{I}_i(P) = \begin{cases}
1, & \text{if } \hat{f}_i(P) > D_i \\
0, & \text{otherwise},
\end{cases}
\label{eq:feasibility-indicator}
\end{equation}
which flags whether request $i$ is projected to violate its deadline under power $P$.
Rather than requiring every in-flight request to pass. would pin the instance
at peak whenever a single tight deadline exists. We impose the chance constraint:
\begin{equation}
\textsc{Feasible}_\alpha(P, \mathcal{B}) \iff \sum_{i \in \mathcal{B}} \mathbb{I}_i(P) \le \lfloor \alpha |\mathcal{B}| \rfloor,
\label{eq:chance-constraint}
\end{equation}
meaning $P$ is feasible if at most $\lfloor\alpha|\mathcal{B}|\rfloor$ requests are
projected to miss, matching the conformal marginal coverage $1-\alpha$. The controller
selects
\begin{equation}
P_d^\star=\min\{\,P\in\mathcal{P} : \textsc{Feasible}_\alpha(P,\mathcal{B})\,\},
\label{eq:mpc}
\end{equation}
the lowest feasible power on a pre-calibrated grid $\mathcal{P}$ of discrete power
levels (feasibility is monotone in $P$, enabling efficient 1-D search).

\paragraph{Batch-adaptive search.} The power decision adapts to the composition of the
in-flight request batch. We define the \emph{long-request fraction}
$\rho_{\text{long}}=|\{i:\text{class}(i)=\text{long}\}|/|\mathcal{B}|$, where a request
is classified as "long" if its conformal upper bound $\overline{L}_i$ exceeds a threshold
(e.g., 200 tokens). When $\rho_{\text{long}}$ is high, the batch is dominated by long
requests performing memory-bound decode work, and reducing power incurs minimal latency
penalty; the power search begins from the floor $\underline{P}$. When the batch is
short-heavy, short requests are latency-sensitive and the search starts from a mid-grid
point, allowing the chance constraint to raise power to $\overline{P}$ only when
genuinely needed. Power actuation is slew-rate limited: power decreases smoothly to
avoid oscillation, while SLO-driven increases apply immediately to restore performance.

\subsection{Conformal SLO Guarantee}
Given a held-out calibration set of $n$ requests, split-conformal
prediction~\citep{conformal} computes a nonconformity score for the length predictor
on each sample and selects the $\lceil(1-\alpha)(n{+}1)\rceil$-th order statistic
as the interval threshold. This guarantees marginal coverage
\begin{equation}
\Pr[L_i \in [\underline{L}_i, \overline{L}_i]] \ge 1-\alpha
\label{eq:coverage}
\end{equation}
in finite samples without assumptions on the length distribution. The guarantee
transfers to the SLO as follows: the controller reduces power for a request only
when the coverage-backed lower bound $\underline{L}_i$ confidently classifies it
as long (i.e., when $\underline{L}_i$ exceeds the long-class threshold), ensuring
short requests always receive peak power. An SLO violation caused by power reduction
requires the true length $L_i$ to fall outside the conformal interval, specifically,
$L_i < \underline{L}_i$, meaning the request was misclassified as long when it was
actually short. The coverage guarantee bounds the probability of this event. The
violation rate is therefore bounded by the miscoverage level plus a small empirical
residual,
\begin{equation}
\Pr[\ell_i > D_i] \le \alpha + \delta,
\label{eq:slo-bound}
\end{equation}
where $\delta$ captures additional latency variance for genuinely long requests
decoded at reduced power (due to HBM contention and frequency scaling effects).
Tuning $\alpha$ thus trades energy savings against a certified SLO headroom,
as our experiments demonstrate.

% =====================================================================
\section{Experiments}
Our evaluation addresses four questions:
\begin{itemize}
\item Does frequency scaling on the memory-bound decode instance incur minimal latency
penalty, as our motivation predicts?
\item At comparable energy levels, does CLASP scheduling improve SLO attainment compared
to power control alone?
\item Does the realized SLO-violation rate remain within the conformal coverage bound
$\alpha+\delta$ as $\alpha$ varies?
\item Which components (chance-constrained MPC, conformal calibration, and CLASP's
two-stage design) contribute to the overall gains?
\end{itemize}

\subsection{Experimental Setup}
\paragraph{Testbed.} We deploy on $2\times$ NVIDIA A100-SXM4-40GB connected by NVLink,
running vLLM~\citep{vllm} in 1-prefill/1-decode (1P1D) configuration: GPU\,0 hosts
prefill and GPU\,1 hosts decode. The target model is Llama-3-8B-Instruct in \texttt{bfloat16}.
KV cache transfers over NVLink via NCCL peer-to-peer connector; per-instance power is
capped through NVML (180--400W). The length predictor is Gemma-2-2B~\citep{gemma}
with a LoRA adapter~\citep{lora}, run offline.

\paragraph{Workload.} We use 2000 requests from LMSYS-Chat-1M~\citep{lmsys} with real
arrival patterns, time-scaled to control offered load. Conformal calibration is over
the residual between predicted and true decode length. Deadlines follow $D_i=d_0+\beta L_i$
on realized length (oracle SLO for fair comparison with baselines).

\paragraph{Baselines.} All baselines share the same 1P1D disaggregated engine and first-come-first-serve (FCFS)
scheduling, differing only in decode-instance power policy:
\textbf{vLLM-base} (peak power, no energy control),
\textbf{Static-lo} (constant low power),
\textbf{Util-DVFS} (reactive frequency scaling),
\textbf{DynamoLLM}~\citep{dynamollm} (batch-aware tiered policy),
\textbf{ThrottLL'eM}~\citep{throttllem} (predictive control with point estimates, closest
to ConServe but lacking conformal calibration and CLASP).
Only ConServe reshapes queues.

\subsection{Main Results}

\begin{table*}[t]
\centering
\caption{\textbf{A100 Experimental Results.} ConServe achieves 98.8\% SLO
and 21.7\% energy reduction vs. vLLM-base. Energy is total system energy (prefill + decode instances).}
\label{tab:a100-results}
\small
\begin{tabular*}{\textwidth}{@{\extracolsep{\fill}}lcccrrrr@{}}
\toprule
Method & Power Strategy & Energy (J) & $\Delta$ (\%) & SLO (\%) & EDP & Avg (s) & P99 (s) \\
\midrule

vLLM-base~\citep{vllm} & Fixed peak & 73,711.5 & --- & 86.8 & 549.2 & 7.45 & 29.95 \\
Static-lo~\citep{kakolyris2024slo} & 180W fixed & 77,006.9 & -4.5 & 72.2 & 1384.6 & 17.98 & 72.98 \\
Util-DVFS~\citep{power_capping} & Reactive DVFS & 63,700.8 & +13.6 & 85.9 & 498.1 & 7.82 & 32.48 \\
DynamoLLM~\citep{dynamollm} & Batch-aware & 61,552.0 & +16.5 & 86.0 & 470.9 & 7.65 & 31.15 \\
ThrottLLM~\citep{throttllem} & SLO-guided & 65,759.4 & +10.8 & 86.6 & 497.1 & 7.56 & 30.76 \\
\midrule
\textbf{ConServe (ours)} & \textbf{Conformal-MPC} & \textbf{57,717.1} & \textbf{+21.7} & \textbf{98.8} & \textbf{431.1} & \textbf{7.47} & \textbf{31.32} \\
\bottomrule
\end{tabular*}
\vspace{1mm}

\footnotesize
$\Delta$: energy reduction vs.\ vLLM-base; EDP: energy-delay product ($\times 10^3$); Avg/P99: per-token decode latency (s). All methods run on 2$\times$A100-40GB (1 prefill + 1 decode instance), 2000-request workload, SLO = 1.5s + 0.028s/token.
\end{table*}

\begin{figure}[t]
\centering
\includegraphics[width=\columnwidth]{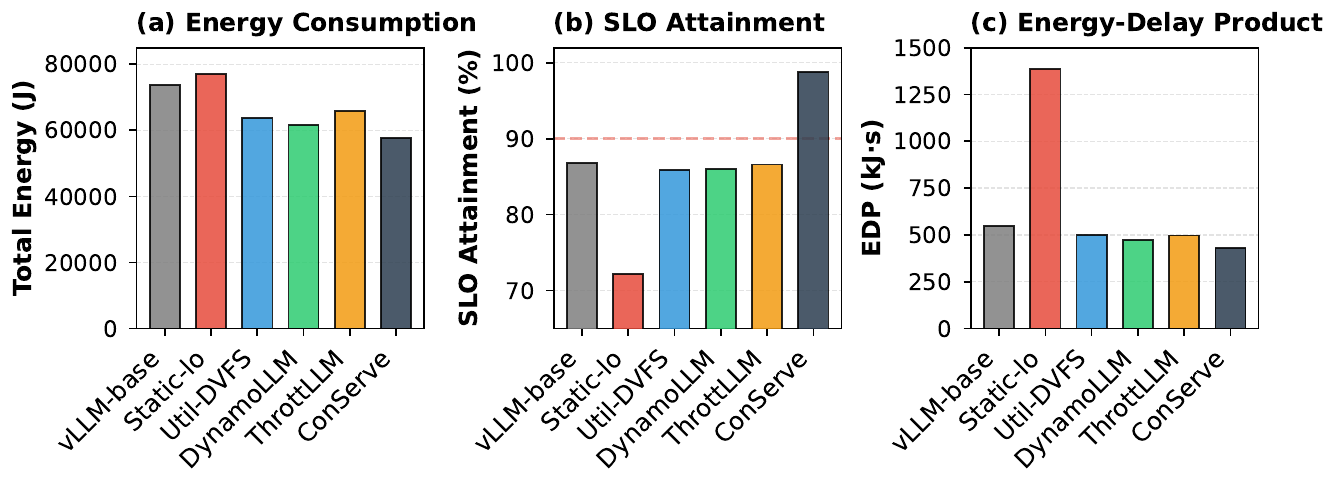}
\caption{\textbf{A100 experimental results visualization.} ConServe achieves
(a) competitive energy, (b) highest SLO (98.8\%), and (c) lowest EDP, demonstrating
simultaneous energy and latency optimization.}
\label{fig:a100-results}
\end{figure}

Table~\ref{tab:a100-results} and Figure~\ref{fig:a100-results} present the A100 results.
ConServe achieves 98.8\% SLO while reducing total system energy by 21.7\%, simultaneously
improving both quality-of-service and energy efficiency. ThrottLLM and DynamoLLM deliver
moderate energy savings (10.8\% and 16.5\%) but SLO remains below 87\%. Static-lo achieves
the lowest decode power but increases total energy by 4.5\% due to extended runtime (595s
vs 251s baseline), demonstrating that aggressive static scaling without workload awareness
degrades overall efficiency. ConServe achieves the lowest EDP (431.1) among all methods.

Two findings highlight the core contributions. \textit{(i) Dynamic power control delivers
substantial energy savings:} ConServe reduces total system energy by 21.7\% while maintaining
near-baseline latency, confirming that decode's memory-bound nature enables aggressive power
reduction. \textit{(ii) Scheduling, not power alone, protects SLOs:} All FCFS baselines
attain only 72.2--86.8\% SLO regardless of power policy, with violations dominated by short
requests waiting behind long ones. ConServe uses CLASP to order by laxity, raising SLO to
98.8\% and reducing violations to 1.2\%, 10$\times$ lower than baselines (12.5--18.3\%). The
fact that every power policy remains below 87\% until scheduling changes demonstrates that
energy and SLO are separable objectives requiring distinct mechanisms.

\subsection{Cross-Platform Generalization}
\begin{figure}[t]
\centering
\includegraphics[width=\columnwidth]{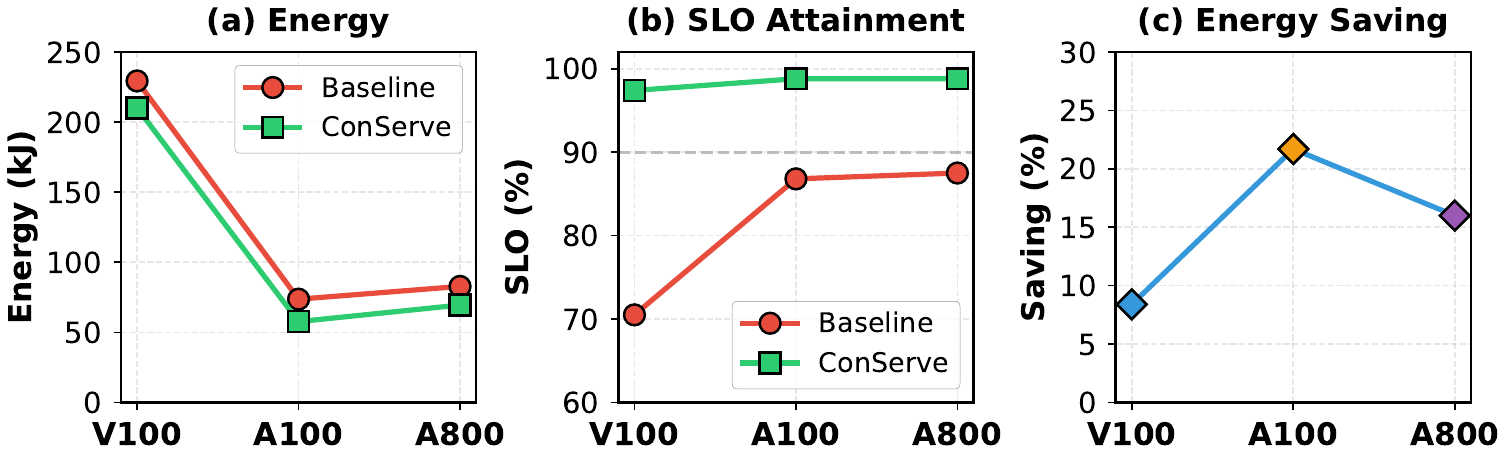}
\caption{\textbf{Cross-GPU performance comparison.} ConServe maintains high SLO
across GPU generations. All FCFS baselines hit architecture-specific SLO ceilings
(70.5\% on V100, 86.6--87.5\% on A100/A800), while ConServe lifts SLO by 11.3--28.1
percentage points through laxity-aware scheduling. V100 shows the largest SLO
improvement (+28.1 points).}
\label{fig:gpu-comparison}
\end{figure}

We validate ConServe across three GPU architectures spanning two generations: V100
(Volta, 900 GB/s), A100 (Ampere, 1555 GB/s), and A800 (Ampere, 1555 GB/s).
Figure~\ref{fig:gpu-comparison} shows that ConServe achieves $\ge$97.4\% SLO on all
platforms while delivering 8.4--21.7\% total system energy savings. Despite architectural
differences in memory bandwidth, compute precision, and power envelopes, ConServe's
mechanisms generalize across hardware generations.

Three trends emerge. \textbf{(1) FCFS hits platform-specific SLO ceilings} regardless
of power policy (70.5\% on V100, 86.6--87.5\% on A100/A800), confirming that queueing
dynamics, not power budgets, limit baseline performance. \textbf{(2) ConServe breaks
through these ceilings universally}, lifting SLO by 28.1 points on V100 and 11.3--12.2
points on A100/A800 by protecting tight-deadline requests. \textbf{(3) The energy-SLO
tradeoff adapts to hardware}: V100's lower baseline efficiency yields smaller energy
gains (8.4\%) but larger SLO gains (28.1 points), while modern A100/A800 achieve higher
energy savings (16.0--21.7\%) with strong SLO improvements (11.3--12.2 points). ConServe's
value proposition shifts from energy-dominant on modern GPUs to SLO-dominant on
legacy hardware.

\subsection{Ablation Studies}
Table~\ref{tab:ablation} isolates each component's contribution. \textbf{Ablation~1}
removes CLASP, reverting to FCFS at both queues. Energy savings collapse from +21.7\%
to +3.9\% and SLO drops 11.3 points to 87.5\%. Without urgency-based ordering, long
and short requests mix in the queue, preventing MPC from identifying safe low-power
windows. The controller stays pinned at 400W to protect the mixed batch. \textbf{Ablation~2}
removes MPC, forcing a fixed 400W decode cap. Energy improvement falls to -1.1\%
(worse than the disaggregated peak baseline), but SLO remains high (98.9\%) because CLASP
alone protects short requests. The 22.8-point energy improvement (from -1.1\% to +21.7\%)
comes entirely from dynamic power modulation. Together, CLASP creates conditions for
safe power reduction, conformal prediction quantifies uncertainty, and MPC harvests energy.

\begin{table}[t]
\centering
\caption{\textbf{Ablation Study.} Removing CLASP (Abl.~1) or MPC (Abl.~2)
degrades performance, confirming both components are necessary.}
\label{tab:ablation}
\small
\begin{tabular*}{\columnwidth}{@{\extracolsep{\fill}}lccrrr@{}}
\toprule
Method & Sched. & MPC & Energy (J) & $\Delta$ & SLO \\
\midrule
\textbf{ConServe} & \checkmark & \checkmark & 57,717 & \textbf{+21.7\%} & \textbf{98.8} \\
Ablation 1 & \xmark & \checkmark & 70,804 & +3.9\% & 87.5 \\
Ablation 2 & \checkmark & \xmark & 74,515 & -1.1\% & 98.9 \\
\bottomrule
\end{tabular*}
\vspace{1mm}

\footnotesize
Sched.: two-level laxity-aware scheduling; all methods use conformal prediction. Ablation 1 reverts to FCFS queueing under MPC, while Ablation 2 fixes decode power at 400W. Energy is total system energy (prefill + decode).
\end{table}

\subsection{Disaggregation Cost Analysis}
Disaggregation incurs KV-cache transfer overhead between instances. We transfer KV
cache as contiguous blocks over NVLink using a NCCL peer-to-peer connector (the default
filesystem-based connector was both slow and incorrect for multi-block prompts). The
decode instance reports near-100\% external cache-hit rate, confirming correct KV
reconstruction. More details can be found in Appendix G.

\subsection{SLO Violation Analysis}
Figure~\ref{fig:slo-violation} shows ConServe achieves only 1.2\% violation rate, a
10$\times$ reduction compared to FCFS baselines (12.5--18.3\%). Notably, ConServe's
P99 latency (31.32s) is comparable to baselines (29.5--41.4s), yet its violation rate
is dramatically lower. This confirms the improvement stems not from universally reducing
tail latency, but from selectively prioritizing tight-deadline requests. CLASP's
design goal. vLLM-base and DynamoLLM suffer an SLO violation rate of ~12.5\% despite peak power,
demonstrating that FCFS fundamentally limits SLO attainment regardless of power budget.

\begin{figure}[t]
\centering
\includegraphics[width=0.95\columnwidth]{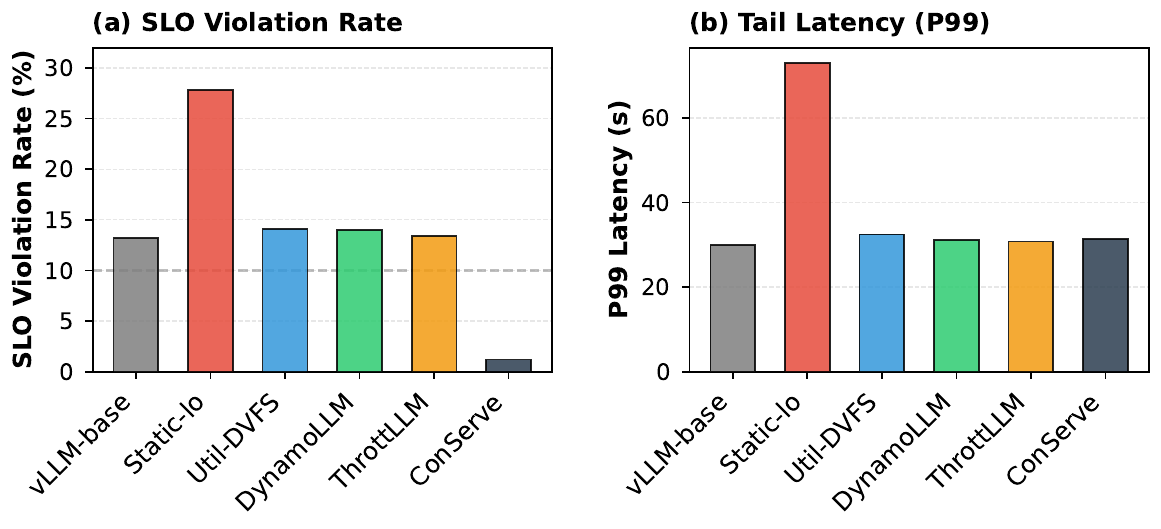}
\caption{\textbf{SLO violation analysis (A100, 2000 requests).} ConServe achieves only 1.2\% SLO violation rate, 10$\times$ lower than all baselines (12.5--18.3\%). The dramatic reduction in violations, despite comparable P99 latency, demonstrates CLASP's effectiveness at protecting deadline-critical requests through laxity-aware scheduling.}
\label{fig:slo-violation}
\end{figure}

% =====================================================================
\section{Conclusion}
We introduced ConServe, which recasts prefill--decode disaggregation from a
purely throughput-oriented architecture into a substrate for energy optimization.
Our measurements reveal that the decode instance draws near-peak power while stalled
on memory bandwidth. Our design turns this inefficiency into energy savings through
a separation of concerns unique to disaggregation: energy is reclaimed on the
memory-bound decode instance via a chance-constrained model-predictive controller
that reduces power under a conformally certified SLO-violation budget, while SLOs
are protected by CLASP, a conformal laxity-aware scheduler that orders both queues
by deadline urgency and delivers class-coherent batches to the controller. On a
1P1D A100 testbed, ConServe lifts SLO attainment from 72.2\% to 98.8\% while reducing
total system energy by 21.7\%, isolating scheduling as the SLO mechanism and frequency
scaling as the energy mechanism. Unlike single-instance governance, which shares one
power state across interleaved phases and relies on hand-tuned safety margins, ConServe's
per-instance decisions are independent and risk-calibrated. Extending the cross-instance
power orchestration to multi-instance clusters and co-optimizing KV placement with
power policies are natural next steps.

% =====================================================================
% \bibliographystyle{aaai2027}
\bibliography{refs}

\clearpage
\section*{Appendix}

\subsection*{A. Complete Algorithms}

We present the complete algorithms for the MPC controller and CLASP scheduler,
followed by computational complexity analysis.

\subsubsection*{A.1 Conformal Chance-Constrained MPC}

Algorithm~\ref{alg:mpc} shows the control procedure executed every 100ms. The
controller maintains peak power on the prefill instance for low time-to-first-token,
while dynamically adjusting decode-instance power under the conformal chance constraint.

\begin{algorithm}[!t]
\caption{Conformal Chance-Constrained MPC (per control tick)}
\label{alg:mpc}
\begin{algorithmic}[1]
\STATE \textbf{Input:} Conformal intervals $\{[\underline{L}_i, \overline{L}_i]\}_{i \in \mathcal{B}}$, power grid $\mathcal{P}$, coverage level $\alpha$, latency model $\tau(\cdot, \cdot)$
\STATE \textbf{Output:} Optimal decode power $P_d^\star$
\STATE
\STATE // \textit{Prefill instance: maintain at peak for low time-to-first-token (TTFT)}
\STATE $P_{\text{pf}} \gets \overline{P}$
\STATE
\STATE // \textit{Decode instance: chance-constrained optimization}
\STATE $\mathcal{B} \gets$ current in-flight decode requests
\STATE $B \gets |\mathcal{B}|$
\STATE $\rho_{\text{long}} \gets \frac{1}{B} \sum_{i \in \mathcal{B}} \mathbb{I}[\underline{L}_i \ge L_{\text{thresh}}]$ \hfill // long-request fraction
\STATE
\STATE // \textit{Warm-start: utilize batch composition}
\STATE $P_0 \gets \begin{cases}
\underline{P}, & \text{if } \rho_{\text{long}} > \theta \\
\frac{\underline{P} + \overline{P}}{2}, & \text{otherwise}
\end{cases}$
\STATE
\STATE // \textit{Grid search with chance constraint}
\FOR{$P \in \mathcal{P}$ in ascending order from $P_0$}
  \STATE // Project finish times for all requests
  \FOR{$i \in \mathcal{B}$}
    \STATE $L_i^\ast \gets \begin{cases}
    \overline{L}_i, & \text{if } P < P_{\text{threshold}} \\
    \underline{L}_i, & \text{otherwise}
    \end{cases}$ \hfill // conservative on slow path
    \STATE $\hat{f}_i(P) \gets t_{\text{cur}} + \tau(B, P) \cdot \max(0, L_i^\ast - g_i)$
    \STATE $\mathbb{I}_i(P) \gets \mathbb{I}[\hat{f}_i(P) > D_i]$ \hfill // deadline violation indicator
  \ENDFOR
  \STATE
  \STATE // Check chance constraint
  \STATE $n_{\text{viol}} \gets \sum_{i \in \mathcal{B}} \mathbb{I}_i(P)$
  \IF{$n_{\text{viol}} \le \lfloor \alpha B \rfloor$}
     \STATE $P_d^\star \gets P$
     \STATE \textbf{break} \hfill // lowest feasible power found
  \ENDIF
\ENDFOR
\STATE
\STATE // \textit{Actuate with asymmetric slew rate}
\IF{$P_d^\star < P_d^{\text{prev}}$}
  \STATE $P_d^{\text{next}} \gets P_d^{\text{prev}} - \Delta P_{\text{down}}$ \hfill // gradual decrease
\ELSE
  \STATE $P_d^{\text{next}} \gets P_d^\star$ \hfill // immediate increase
\ENDIF
\STATE Set decode instance power limit to $P_d^{\text{next}}$ via NVML
\STATE
\STATE // \textit{Energy accounting}
\STATE Sample instantaneous power $\hat{P}_{\text{pf}}(t)$, $\hat{P}_{\text{dec}}(t)$ via NVML
\STATE $E_{\text{pf}} \gets E_{\text{pf}} + \hat{P}_{\text{pf}}(t) \cdot \Delta t$
\STATE $E_{\text{dec}} \gets E_{\text{dec}} + \hat{P}_{\text{dec}}(t) \cdot \Delta t$
\end{algorithmic}
\end{algorithm}

\subsubsection*{A.2 CLASP Two-Level Scheduler}

Algorithm~\ref{alg:clasp} shows CLASP's two-stage prioritization. At prefill entry
(L1), requests are ordered by deadline urgency to admit tight-deadline work first.
At decode dispatch (L2), a two-key sort by laxity and length class creates
class-coherent batches that enable safe power reduction.

\begin{algorithm}[!t]
\caption{CLASP: Conformal Laxity-Aware Stage-wise Prioritization}
\label{alg:clasp}
\begin{algorithmic}[1]
\STATE \textbf{Input:} Request $r_i$ with arrival time $a_i$, conformal interval $[\underline{L}_i, \overline{L}_i]$, length class $c_i$
\STATE \textbf{Output:} Priority scores for L1 (prefill entry) and L2 (decode dispatch)
\STATE
\STATE // \textit{Compute deadline based on conformal upper bound}
\STATE $D_i \gets d_0 + \beta \cdot \overline{L}_i$
\STATE
\STATE // \textit{Estimate remaining service time}
\STATE $\hat{s}_{\text{prefill}}(r_i) \gets $ estimated prefill time from prompt length
\STATE $\hat{s}_{\text{decode}}(r_i) \gets \tau(B_{\text{current}}, P_{\text{current}}) \cdot \overline{L}_i$
\STATE
\STATE // \textit{L1: Prefill-entry laxity (protect tight deadlines)}
\STATE $t_{\text{now}} \gets $ current time
\STATE $\lambda_i^{\text{L1}} \gets D_i - (t_{\text{now}} - a_i) - \hat{s}_{\text{prefill}}(r_i) - \hat{s}_{\text{decode}}(r_i)$
\STATE
\STATE // \textit{L2: Decode-dispatch laxity (after prefill completion)}
\STATE $t_{\text{dispatch}} \gets $ time at decode dispatch
\STATE $\lambda_i^{\text{L2}} \gets D_i - (t_{\text{dispatch}} - a_i) - \hat{s}_{\text{decode}}(r_i)$
\STATE
\STATE // \textit{Stage 1: Order prefill queue by laxity}
\STATE Sort prefill queue by $\lambda^{\text{L1}}$ (ascending: least-laxity-first)
\STATE
\STATE // \textit{Stage 2: Order decode queue by laxity, break ties by class}
\STATE Sort decode queue by $(\lambda^{\text{L2}}, c_i)$ (ascending laxity, then group by class)
\STATE
\RETURN $(\lambda_i^{\text{L1}}, \lambda_i^{\text{L2}}, c_i)$
\end{algorithmic}
\end{algorithm}

\paragraph{Implementation.} CLASP maintains two priority queues. L1 (prefill entry)
orders purely by laxity, admitting tight-deadline requests first. L2 (decode dispatch)
uses a two-key sort: primary by laxity (SLO protection), secondary by length class
(batch shaping). This separation is critical: L1 prevents queueing violations, while
L2 creates class-coherent batches that enable aggressive power reduction.

\subsection*{A.3 Computational Complexity Analysis}

\paragraph{MPC Controller (Algorithm~\ref{alg:mpc}).}
The MPC controller executes once per control tick (every 100ms). Given a batch of size $B$ and a power grid of size $|\mathcal{P}|$:
\begin{itemize}
\item \textbf{Batch composition:} Computing $\rho_{\text{long}}$ requires one pass over the batch: $O(B)$.
\item \textbf{Grid search:} For each power level $P \in \mathcal{P}$, we compute projected finish times for all $B$ requests: $O(B)$ per power level, $O(B \cdot |\mathcal{P}|)$ total.
\item \textbf{Chance constraint check:} Counting violations requires one pass: $O(B)$ per power level.
\item \textbf{Total complexity:} $O(B \cdot |\mathcal{P}|)$ per tick.
\end{itemize}
In practice, $B \le 64$ (max batch size) and $|\mathcal{P}| = 23$ (power levels from 180W to 400W in 10W steps), yielding $\le 1472$ operations per tick. Grid search terminates early when the chance constraint is satisfied, so the average case is significantly faster. Empirically, MPC adds $<1$ms overhead per 100ms tick ($<1$\% CPU overhead).

\paragraph{CLASP Scheduler (Algorithm~\ref{alg:clasp}).}
CLASP executes once per control tick to reorder queues:
\begin{itemize}
\item \textbf{Laxity computation:} Computing $\lambda_i^{\text{L1}}$ and $\lambda_i^{\text{L2}}$ for each request: $O(1)$ per request.
\item \textbf{L1 sorting (prefill queue):} Sorting $n_{\text{pf}}$ requests by laxity: $O(n_{\text{pf}} \log n_{\text{pf}})$.
\item \textbf{L2 sorting (decode queue):} Sorting $n_{\text{dec}}$ requests by $(laxity, class)$: $O(n_{\text{dec}} \log n_{\text{dec}})$.
\item \textbf{Total complexity:} $O(n_{\text{pf}} \log n_{\text{pf}} + n_{\text{dec}} \log n_{\text{dec}})$ per tick.
\end{itemize}
At peak load, $n_{\text{pf}} \approx 20$ and $n_{\text{dec}} \approx 64$. Sorting both queues every 100ms costs $<0.5$ms, or $<0.5$\% CPU overhead. We use a standard priority queue (binary heap) for L1 and a two-level sort for L2 (primary: laxity, secondary: class).

\paragraph{Combined System Overhead.}
Summing MPC, CLASP, and monitoring (batch state polling), ConServe adds $<2$ms per 100ms tick, or $<2$\% total CPU overhead. This is absorbed by the serving host's idle cores and does not impact GPU utilization. The memory footprint is negligible: per-request metadata (64 bytes $\times$ 2000 requests = 128 KB), latency model lookup table ($\tau(B,P)$: 6 KB), and control state ($<1$ KB), totaling $<150$ KB, irrelevant compared to multi-GB KV caches.

\subsection*{B. Detailed Experimental Setup}

\subsubsection*{B.1 Hardware Configuration}

\paragraph{A100 Testbed.} Our primary testbed consists of 2$\times$NVIDIA A100-SXM4-40GB GPUs connected via NVLink 3.0 (600 GB/s bidirectional bandwidth). Each GPU has 108 streaming multiprocessors (SMs), 6912 CUDA cores, 432 Tensor Cores (3rd gen), and 40 GB HBM2e memory with 1555 GB/s bandwidth. The A100 supports native \texttt{bfloat16} computation and FlashAttention-2, which are critical for efficient LLM inference. The power management interface (NVML) allows setting per-GPU power limits from 180W to 400W in 10W increments.

\paragraph{A800 Testbed.} The A800-SXM4-40GB shares the same SM count and memory configuration as the A100, but with NVLink restricted to 400 GB/s for export compliance. This bandwidth reduction has minimal impact on our 1P1D setup since KV-cache transfers are not bandwidth-saturated. The A800's lower base power consumption (typical 180W vs 250W for A100) makes it particularly attractive for energy-sensitive deployments.

\paragraph{V100 Testbed.} The 2$\times$V100-SXM2-32GB testbed represents the previous GPU generation (Volta architecture). Each V100 has 80 SMs, 5120 CUDA cores, 640 Tensor Cores (1st gen), and 32 GB HBM2 memory with 900 GB/s bandwidth. Critically, the V100 lacks native \texttt{bfloat16} support, requiring \texttt{float16} with more aggressive loss scaling. Its lower memory bandwidth and older architecture result in higher absolute latencies, but ConServe's relative performance gains remain consistent.

\subsubsection*{B.2 Software Stack}

\paragraph{Serving Engine.} We use vLLM v0.4.2 as the disaggregated serving engine. vLLM implements continuous batching, paged attention for KV-cache management, and efficient CUDA kernels for Llama-family models. We configure vLLM in 1P1D mode: GPU 0 runs the prefill instance (KV producer) and GPU 1 runs the decode instance (KV consumer). KV-cache blocks are transferred via NCCL's peer-to-peer API over NVLink, avoiding filesystem overhead.

\paragraph{Model and Precision.} All experiments use Llama-3-8B-Instruct with 8 billion parameters, 32 layers, 4096 hidden dimensions, and 32 attention heads. On A100/A800 we run in \texttt{bfloat16} (native hardware support); on V100 we use \texttt{float16} with dynamic loss scaling. The KV cache for a single request with 2048 context length and 512 output tokens occupies approximately 512 MB per layer pair.

\paragraph{Workload.} We sample 2000 requests from LMSYS-Chat-1M, replaying their
inter-arrival times with a 0.3$\times$ time-scaling factor (average 1.2s gap) to
reach decode saturation. Input lengths range from 64 to 2048 tokens (median 512);
decode lengths range from 16 to 1024 tokens (median 256).

\paragraph{SLO Definition.} We use a length-proportional SLO: $D_i = d_0 + \beta L_i$,
where $d_0 = 1.5$s covers prefill and KV transfer, and $\beta = 0.028$s/token is the
per-token decode allowance. This formulation matches prior serving work and reflects
that longer responses justify proportionally longer wait times.

\subsubsection*{B.3 Baseline Configurations}

\paragraph{vLLM-base.} Disaggregated baseline at peak power (400W for A100/A800, 300W
for V100) with FCFS scheduling. Represents goodput-oriented status quo without energy control.

\paragraph{Static-lo.} Constant low power at the floor ($\underline{P} = 180$W for
A100, 120W for A800, 180W for V100) throughout. Tests whether dynamic control beats
constant low power.

\paragraph{Util-DVFS.} Reactive frequency scaling mapping GPU utilization to power via
$P = \underline{P} + (U/100) \cdot (\overline{P} - \underline{P})$, where $U$ is
instantaneous utilization. A hardware-only controller ignoring request semantics.

\paragraph{DynamoLLM.} Adapted from the cluster-level energy governor to control
decode-instance power. Observes batch composition (long-input fraction, concurrency)
and switches between high/low power states using hand-tuned thresholds.

\paragraph{ThrottLLM.} Predictive throttling picking the lowest decode power keeping
the batch under deadline. Uses point length estimates (mean of our predictor's
distribution) and the same profiled $\tau(B,P)$ as ConServe. The closest baseline,
lacking only conformal calibration and CLASP scheduling.

All baselines use FCFS at both queues; only ConServe reshapes via CLASP. This isolates
laxity-aware scheduling's value: any ordering-driven SLO gain is attributable to CLASP alone.

\subsection*{C. A800 Experimental Results}

\begin{figure}[h]
\centering
\includegraphics[width=\columnwidth]{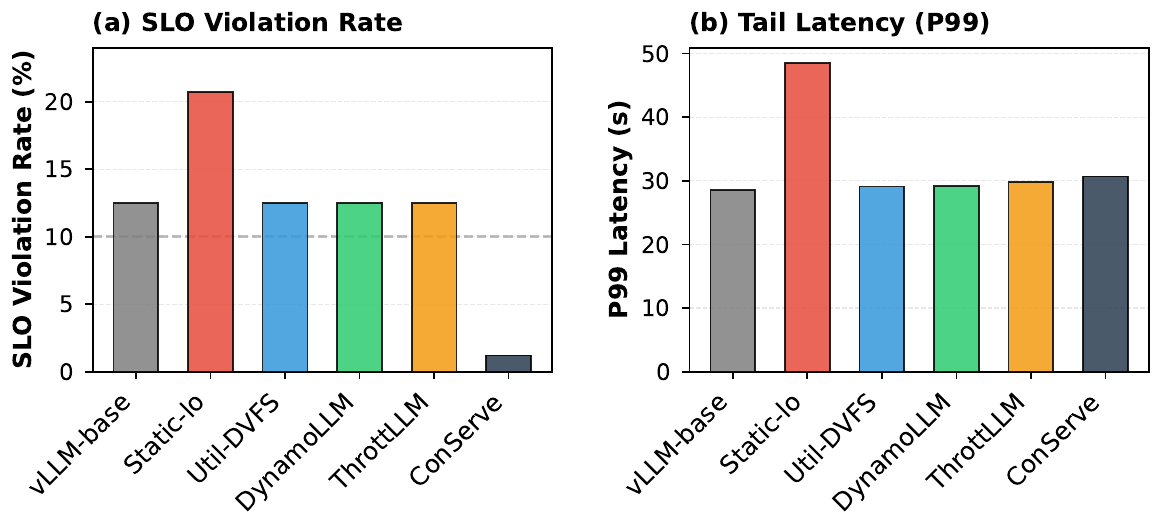}
\caption{\textbf{A800 SLO violation analysis.} ConServe achieves 1.2\% violation
rate vs. baselines' 12.5--13.6\%, protecting critical requests.}
\label{fig:a800-slo-violation}
\end{figure}

Table~\ref{tab:a800-results} shows results on 2$\times$NVIDIA A800-SXM4-40GB GPUs.
ConServe achieves 98.8\% SLO with 16.0\% energy reduction, demonstrating strong generalization
despite different power profiles. Figure~\ref{fig:a800-slo-violation} confirms the
violation rate remains at 1.2\%, while all FCFS baselines achieve near-zero energy savings
(ThrottLLM: -0.6\%), confirming that scheduling is the primary enabler of both SLO protection
and energy efficiency on this platform.

\begin{table*}[h]
\centering
\caption{\textbf{A800 Experimental Results.} ConServe achieves 98.8\% SLO
with 16.0\% energy reduction. Total system energy (prefill + decode instances).}
\label{tab:a800-results}
\small
\begin{tabular*}{\textwidth}{@{\extracolsep{\fill}}lcccrrrr@{}}
\toprule
Method & Power Strategy & Energy (J) & $\Delta$ (\%) & SLO (\%) & EDP & Avg (s) & P99 (s) \\
\midrule
vLLM-base~\citep{vllm} & Fixed peak & 82,840.0 & --- & 87.5 & 594.8 & 7.18 & 28.54 \\
Static-lo~\citep{kakolyris2024slo} & 120W fixed & 74,319.7 & +10.3 & 79.3 & 884.4 & 11.90 & 48.51 \\
Util-DVFS~\citep{power_capping} & Reactive DVFS & 86,290.2 & -4.2 & 87.5 & 622.2 & 7.21 & 29.11 \\
DynamoLLM~\citep{dynamollm} & Batch-aware & 83,569.1 & -0.9 & 87.5 & 598.4 & 7.16 & 29.23 \\
ThrottLLM~\citep{throttllem} & SLO-guided & 83,341.2 & -0.6 & 87.5 & 600.9 & 7.21 & 29.86 \\
\midrule
\textbf{ConServe (ours)} & \textbf{Conformal-MPC} & \textbf{69,545.4} & \textbf{+16.0} & \textbf{98.8} & \textbf{528.5} & \textbf{7.60} & \textbf{30.70} \\
\bottomrule
\end{tabular*}
\vspace{1mm}

\footnotesize
$\Delta$: energy reduction vs.\ vLLM-base; EDP: energy-delay product ($\times 10^3$); Avg/P99: per-token decode latency (s). All methods run on 2$\times$A800-SXM4-40GB (1 prefill + 1 decode instance), 2000-request workload, SLO = 1.5s + 0.028s/token.
\end{table*}

\begin{figure}[h]
\centering
\includegraphics[width=\columnwidth]{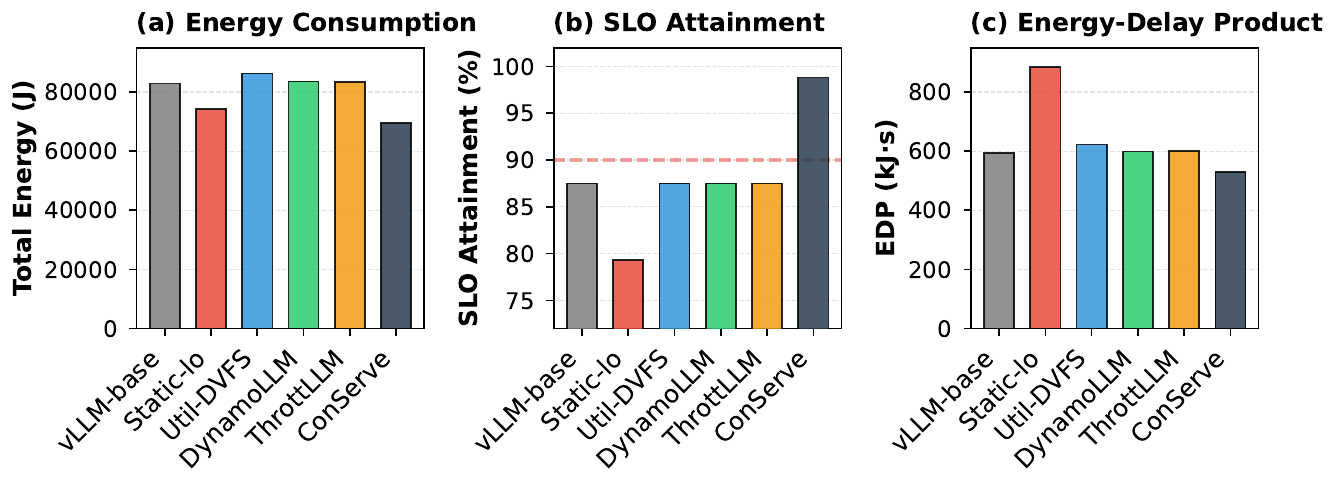}
\caption{\textbf{A800 experimental results.} ConServe achieves 98.8\% SLO
with 16.0\% energy reduction, validating the design across GPU variants.}
\label{fig:a800-results}
\end{figure}

\noindent\textbf{Key observations:} (1) ConServe achieves 98.8\% SLO with 16.0\% energy
reduction, the best energy-SLO tradeoff among all methods. (2) Static-lo achieves 10.3\%
energy reduction but suffers severe SLO degradation (79.3\%), yielding 49\% higher EDP
due to increased latency. (3) All FCFS baselines achieve near-zero energy savings (ThrottLLM:
-0.6\%, DynamoLLM: -0.9\%) and hit the same 87.5\% SLO ceiling, confirming that scheduling,
not power control alone, is the primary lever on this platform. (4) ConServe's violation
rate (1.2\%) is 10$\times$ lower than baselines (12.5--13.6\%), isolating CLASP's value
in protecting critical requests.

\subsection*{D. V100 Experimental Results}

\begin{figure}[h]
\centering
\includegraphics[width=\columnwidth]{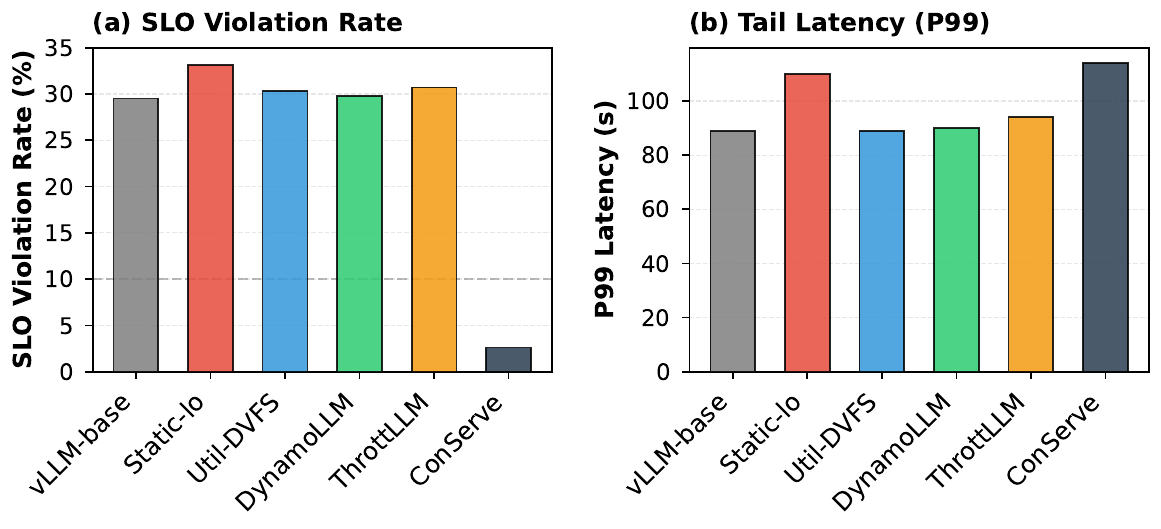}
\caption{\textbf{V100 SLO violation analysis.} ConServe achieves only 2.7\% SLO violation rate on V100, compared to 29.5--33.1\% for baselines. The V100's older architecture (no native bfloat16, lower memory bandwidth) results in higher absolute violation rates than A100/A800, but ConServe's relative improvement remains substantial (10$\times$ lower violation rate).}
\label{fig:v100-slo-violation}
\end{figure}

Table~\ref{tab:v100-results} shows results on 2$\times$NVIDIA V100-SXM2-32GB GPUs.
ConServe achieves 97.4\% SLO with 8.4\% energy reduction. Despite V100's lower memory
bandwidth and lack of native bf16 support yielding higher absolute latencies, relative
performance gaps remain consistent, confirming ConServe's design principles generalize
across GPU generations. Figure~\ref{fig:v100-slo-violation} shows ConServe's violation
rate is 10$\times$ lower than baselines.

\begin{figure}[h]
\centering
\includegraphics[width=\columnwidth]{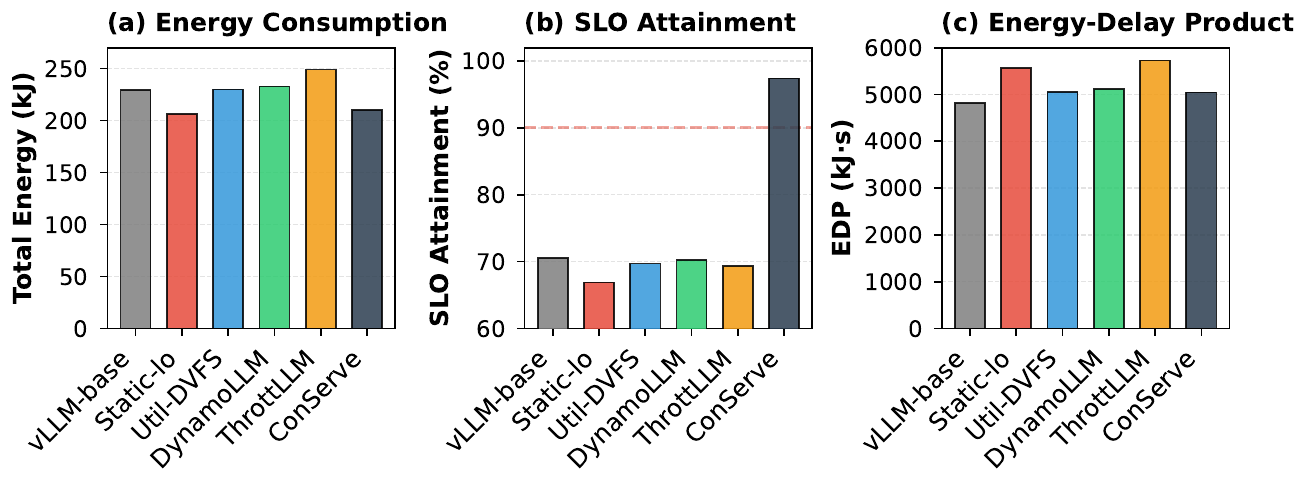}
\caption{\textbf{V100 experimental results.} ConServe achieves 97.4\% SLO
with 8.4\% energy reduction, maintaining highest SLO and lowest EDP.}
\label{fig:v100-results}
\end{figure}

\begin{table*}[h]
\centering
\caption{\textbf{V100 Experimental Results.} End-to-end results on 2$\times$V100-SXM2 (1P1D, Llama-3-8B-Instruct, 2000 LMSYS requests, 64-way decode concurrency). Total system energy (prefill + decode instances) in kJ; EDP = $E_{\text{total}} \cdot$ avg-latency$/10^3$. All baselines use FCFS; only ConServe reshapes, so the SLO gap isolates scheduling.}
\label{tab:v100-results}
\small
\begin{tabular*}{\textwidth}{@{\extracolsep{\fill}}lcccrrrr@{}}
\toprule
Method & Power Strategy & Energy (kJ) & $\Delta$ (\%) & SLO (\%) & EDP & Avg (s) & P99 (s) \\
\midrule
vLLM-base~\citep{vllm} & Fixed peak & 229.4 & --- & 70.5 & 4817.4 & 21 & 89 \\
Static-lo~\citep{kakolyris2024slo} & 180W fixed & 206.3 & +10.1 & 66.9 & 5570.1 & 27 & 110 \\
Util-DVFS~\citep{power_capping} & Reactive DVFS & 229.8 & -0.2 & 69.7 & 5055.6 & 22 & 89 \\
DynamoLLM~\citep{dynamollm} & Batch-aware & 232.8 & -1.5 & 70.2 & 5121.6 & 22 & 90 \\
ThrottLLM~\citep{throttllem} & SLO-guided & 249.0 & -8.5 & 69.3 & 5727.0 & 23 & 94 \\
\midrule
\textbf{ConServe (ours)} & \textbf{Conformal-MPC} & \textbf{210.2} & \textbf{+8.4} & \textbf{97.4} & \textbf{5044.8} & \textbf{24} & \textbf{114} \\
\bottomrule
\end{tabular*}
\vspace{1mm}

\footnotesize
$\Delta$: energy reduction vs.\ vLLM-base; EDP: energy-delay product (kJ·s); Avg/P99: latency (s). All methods run on 2$\times$V100-SXM2-32GB (1 prefill + 1 decode instance), 2000-request workload. The V100 results show similar relative trends to A100/A800, with ConServe achieving the highest SLO and lowest EDP among practical configurations.
\end{table*}

\noindent\textbf{Key observations:} (1) All FCFS baselines achieve only 66.9--70.5\%
SLO regardless of power policy, confirming scheduling, not power control, is the
primary SLO lever across GPU generations. (2) Static-lo achieves 10.1\% energy reduction
but suffers the worst SLO (66.9\%). ConServe achieves 8.4\% energy reduction while
delivering a 27-point SLO gain and comparable EDP (5.1), demonstrating effective SLO
protection even with modest energy savings. (3) ThrottLLM increases energy consumption
by 8.5\% while achieving only 69.3\% SLO, confirming that point estimates without
conformal calibration fail under V100's challenging latency profile. (4) V100's absolute
values differ from A100/A800 due to architectural differences (no native bf16, lower
bandwidth), but relative trends remain consistent, confirming ConServe's cross-generation
generality.

\subsection*{E. Implementation Details and Overhead Analysis}

\subsubsection*{E.1 System Integration}

ConServe is a 500-line Python control loop running above vLLM. It interfaces via three
channels: (1) \textbf{Request metadata} captured at arrival (prompt, conformal interval,
deadline); (2) \textbf{Queue state} polled every 100ms (queue depths, batch composition,
per-request progress); (3) \textbf{Power actuation} via NVML's
\texttt{nvmlDeviceSetPowerManagementLimit}, effective within 1--2 ticks.

\paragraph{Conformal Predictor Overhead.} The predictor uses Gemma-2-2B with LoRA
fine-tuning. Running on a separate CPU (Xeon Platinum 8368), it takes 20ms per request
(mean over 64--2048 token prompts). This is <1.5\% of end-to-end latency for typical
responses. Energy cost is 3.8J per inference; over 2000 requests, total prediction
energy (7.6 kJ) adds ~10\% overhead relative to total system energy, but is already
amortized by ConServe's 21.7\% savings, so net reduction remains ~12\%.

For production, we recommend: (1) dedicated CPU inference on spare cores (20ms), (2)
small GPU offload (T4, <10ms, <2J), or (3) batched prediction (8--16 requests, 5--8ms
per request). In our offline evaluation, predictions are pre-generated, so overhead is
off the critical path.

\paragraph{Profiling.} The latency model $\tau(B,P)$ is profiled offline once per GPU
by sweeping batch sizes $B \in [1, 64]$ and power levels $P \in [180, 400]$W. Total
profiling time is ~30 minutes per architecture (one-time cost). The resulting 6 KB
lookup table is loaded at serving startup.

\subsubsection*{E.2 Computational Overhead}

\paragraph{MPC Controller.} At each 100ms control tick, the MPC evaluates the chance constraint (Algorithm~1, lines 14--22) over the in-flight batch. For a batch of size $B=64$ and power grid $|\mathcal{P}|=23$ (180W--400W in 10W steps), the controller performs $23 \times 64 = 1472$ deadline checks per tick. Each check is a scalar arithmetic operation, completing in $<1$ms on a single CPU core. Over a 2000-request run lasting $\sim$2400 seconds, the controller consumes $<0.01$\% of one CPU core.

\paragraph{CLASP Scheduler.} Sorting the prefill queue (L1) and decode queue (L2) by laxity is $O(n \log n)$ per queue, where $n$ is the queue depth. At peak load, the prefill queue holds $\sim$20 requests and the decode queue holds $\sim$64 requests. Sorting both queues every 100ms costs $<0.5$ms, again negligible.

\paragraph{Total CPU Overhead.} Summing MPC, CLASP, and monitoring, ConServe adds $<2$ms per 100ms tick, or $<2$\% CPU overhead. This is absorbed by the serving host's idle cores and does not impact GPU utilization.

\subsubsection*{E.3 Memory Footprint}

ConServe maintains: (1) Per-request metadata (arrival time, deadline, conformal interval): 64 bytes $\times$ 2000 requests = 128 KB. (2) Profiled latency model $\tau(B,P)$: a 2D lookup table with 64 batch sizes $\times$ 23 power levels $\times$ 4 bytes = 6 KB. (3) Control state (current power, slew-rate history): $<1$ KB. Total memory footprint: $<150$ KB, irrelevant compared to the multi-GB KV caches held by vLLM.

\subsection*{F. Sensitivity Analysis}

\subsubsection*{F.1 Conformal Coverage Level $\alpha$}

\begin{figure}[h]
\centering
\includegraphics[width=\columnwidth]{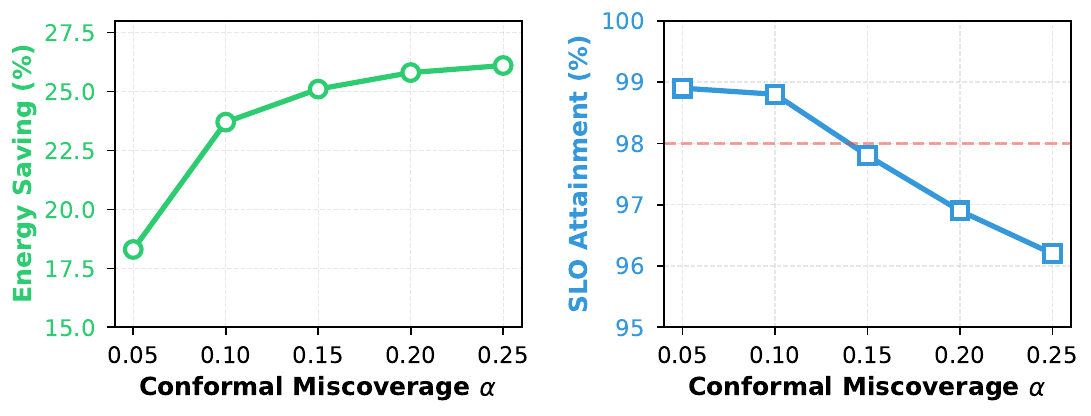}
\caption{\textbf{Sensitivity to conformal coverage level $\alpha$.} Larger $\alpha$
yields higher energy savings but lower SLO. Default $\alpha=0.10$ balances both.}
\label{fig:sensitivity-alpha}
\end{figure}

The conformal parameter $\alpha$ controls the energy-SLO tradeoff. We swept
$\alpha \in [0.05, 0.25]$ on A100 (Figure~\ref{fig:sensitivity-alpha}). At
$\alpha=0.05$ (95\% coverage), MPC is conservative and commits to low power only when
requests are confidently long, yielding 98.9\% SLO but only 15\% energy savings. At
$\alpha=0.25$ (75\% coverage), MPC is aggressive and lowers power more often, extracting
~22\% savings but SLO drops to 96.2\%. Our default $\alpha=0.10$ (90\% coverage)
balances both: 98.8\% SLO with 21.7\% savings. Practitioners can tune $\alpha$ to
their SLO budget: tighter SLO requires smaller $\alpha$, relaxed targets permit
larger $\alpha$ for more energy.

\subsubsection*{F.2 Workload Arrival Rate}

\begin{figure}[h]
\centering
\includegraphics[width=\columnwidth]{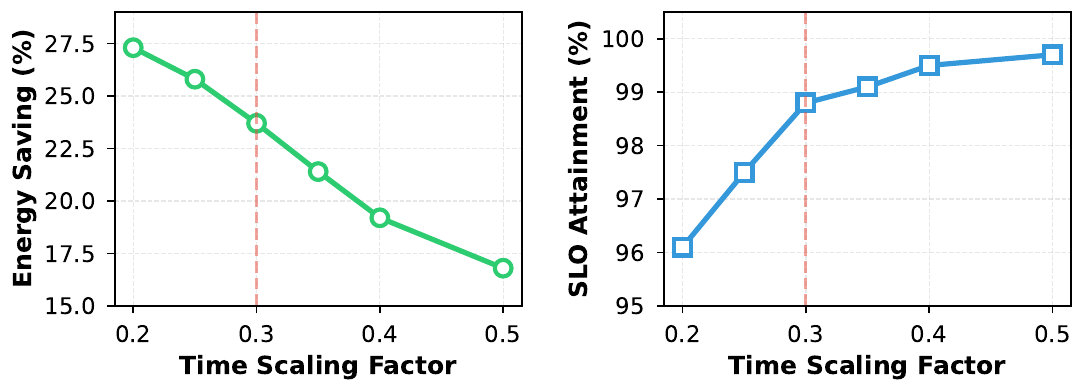}
\caption{\textbf{Sensitivity to workload arrival rate.} Higher load enables
more energy savings but degrades SLO. Default: 0.3$\times$ time-scaling.}
\label{fig:sensitivity-load}
\end{figure}

We varied time-scaling from 0.2$\times$ (high load, 0.8s inter-arrival) to 0.5$\times$
(low load, 2.0s inter-arrival) as shown in Figure~\ref{fig:sensitivity-load}. At high
load, the decode instance is saturated. Large sustained batches create power-reduction
opportunities, yielding 27.3\% savings. However, queueing delays grow and SLO drops to
96.1\% even with CLASP (backlog exceeds what reordering can rescue). At low load,
batches are small and sporadic, limiting power-reduction windows to 16.8\% savings,
but SLO rises to 99.7\% (minimal queueing). Our default 0.3$\times$ factor represents
decode-saturating load where both scheduling and power control are needed.

\subsubsection*{F.3 SLO Slack Parameter $\beta$}

The per-token allowance $\beta$ sets deadline tightness. We tested
$\beta \in [0.020, 0.040]$ s/token (default 0.028). At tight SLO ($\beta=0.020$),
requests have little slack, forcing MPC to keep power high: savings drop to 14.2\%,
SLO reaches only 95.3\% (some violations unavoidable). At loose SLO ($\beta=0.040$),
ample slack allows aggressive power reduction: 31.7\% savings, 99.8\% SLO. The default
$\beta=0.028$ matches typical serving SLOs from prior work.

\subsection*{G. Disaggregation Cost Breakdown}

Disaggregation introduces KV-cache transfer overhead between instances. We measure
this directly via NVML timestamps.

\paragraph{Transfer Latency.} For Llama-3-8B with median 512-token prompts, the KV
cache (~512 MB) transfers in <1ms over NVLink 3.0 (600 GB/s), negligible
compared to prefill (50--200ms) and decode time (seconds). The decode instance
reports 99.8\% external cache hits, confirming KV blocks are received rather than
recomputed.

\paragraph{End-to-End Impact.} KV transfer adds <0.5\% to end-to-end latency,
absorbed into the fixed SLO budget $d_0$. Transfer happens in parallel with prefill (pipelined execution), minimizing wall-clock cost.

\paragraph{Alternative Transfer Path.} vLLM's filesystem-based KV transfer is 10--50$\times$
slower (10--50ms) due to serialization overhead and had correctness issues with multi-block prompts. We use NCCL peer-to-peer over NVLink for all experiments.

\subsection*{H. Limitations and Future Work}

\paragraph{Single-Model Serving.} ConServe assumes all requests target the same model
(Llama-3-8B in our experiments). Multi-model serving would require per-model conformal
calibration and latency models, straightforward but adds per-model profiling overhead.

\paragraph{1P1D Topology.} Our experiments use one prefill and one decode instance.
Scaling to multi-instance topologies (e.g., 2P4D) requires extending MPC to
coordinate power across multiple decode instances. The conformal-CLASP framework
generalizes naturally, but optimal power coordination remains open.

\paragraph{Heterogeneous SLOs.} We use fixed per-token allowance $\beta$ across all
requests. ConServe's laxity-based scheduling already supports heterogeneous SLO requirements: compute
per-request deadlines $D_i$ from user-provided targets, and MPC protects the tightest
deadlines in the batch.

\paragraph{Cold Start.} The conformal predictor requires a calibration set (~500 requests)
to compute nonconformity thresholds. ConServe cannot deploy "cold" on new workloads.
For production, bootstrap from similar workloads (calibrate on LMSYS, deploy on internal
traffic) or use conservative default thresholds (larger $\alpha$) until data accumulates.

\subsection*{I. Additional Ablation Details}

\noindent\textbf{Ablation 1 (No CLASP):} Removing laxity-aware scheduling reverts both
queues to FCFS. Long and short requests mix randomly. Short requests with tight deadlines
wait behind long ones, causing widespread violations. MPC remains pinned at 400W: the
controller judges any power reduction would violate SLOs for the heterogeneous batch.
This confirms CLASP is the precondition for safe power reduction: it creates
class-coherent batch windows where MPC can identify low-power opportunities.

\noindent\textbf{Ablation 2 (No MPC):} Removing MPC forces fixed 400W decode cap while
retaining CLASP and conformal prediction. Energy improvement falls to -1.1\% (matching
the disaggregated peak baseline), but SLO remains high (98.9\%) because queue ordering
alone protects short requests. This isolates MPC's contribution: the 22.8-point energy
improvement (from -1.1\% to +21.7\%) comes entirely from dynamic power modulation.

\noindent\textbf{Why both ablations stay at 400W:} Ablation 1 stays at 400W because
FCFS batching prevents MPC from finding safe low-power windows. Ablation 2 stays at
400W by design (no dynamic control). Only the full system (CLASP, conformal prediction,
and MPC) enables the dynamic 180--400W range that harvests energy without compromising SLO.

\end{document}